\documentclass{article}

\usepackage[dblblindworkshop, final]{neurips_2026}

\usepackage[utf8]{inputenc} 
\usepackage[T1]{fontenc}    
\usepackage{hyperref}       
\usepackage{url}            
\usepackage{booktabs}       
\usepackage{amsfonts}       
\usepackage{nicefrac}       
\usepackage{microtype}      
\usepackage{xcolor}         

\usepackage{amsmath}
\usepackage{amssymb}
\usepackage{graphicx}
\usepackage{float}

\title{Placing the Bottleneck: Spatial Latent Scene Representations for World Models}
\workshoptitle{World Models in Physical AI}

\author{%
  Maciej Lewandowski \\
  University of Manchester, UK\\
  \texttt{maciej.lewandowski@} \\
  \texttt{postgrad.manchester.ac.uk} \\
  \And
  Michael Pearce \\
  Graphcore \\
  \texttt{michaelp@graphcore.ai} \\
  \AND
  Tsun-Yi Yang \\
  Graphcore \\
  \texttt{tsunyiy@graphcore.ai} \\
  \And
  Thomas J.\ Cashman \\
  Graphcore \\
  \texttt{tomca@graphcore.ai} \\
}

\begin{document}

\maketitle

\begin{abstract}

Reliable and useful models of the physical world must preserve geometric structure as they generate
predictions across viewpoints. We explore scene representations that can integrate observations
to satisfy repeated queries under novel viewpoints, to give geometrically-consistent predictions.
Highway Novel View Synthesis architectures preserve observation-derived features and their camera provenance, achieving strong reconstruction quality but with representation and decoder-visible context that grow with the number of observations. Fixed bottlenecks instead compress observations into
a bounded, target-independent scene memory, making them attractive as compact and reusable world
representations, but often at the cost of reduced reconstruction quality. We investigate whether
this performance gap between highway and bottleneck approaches is caused only by information
compression, or also by the loss of an explicit geometric relation between the scene representation
and the renderer.
In a scaled-down SVSM architecture, adding scene tokens to a fixed bottleneck provides modest performance gains: the gap remains $1.5$ dB even with as many tokens as the highway.
We then propose a spatially-placed bottleneck variant of SceneTok, in which
each latent slot is assigned a 3D region.
A shared parameter-free relation between patch-centre
rays and latent cells guides both context-to-memory writes and memory-to-target reads. On the CLEVR-TR dataset,
spatial placement makes additional memory capacity substantially more useful: in a model with $500$ scene tokens, spatial placement improves mean-scene PSNR by $3.04$ dB. 
The resulting memory supports localized scene edits: masking geometry-selected groups
of cells produces spatially-concentrated changes in the rendered scene, giving the latent memory a
spatially-interpretable structure. We validate this approach on MultiShapeNet, and find that the
spatial variant improves six matched model-scale and memory-capacity configurations by $0.70$--$1.08$ dB.
Together, these results suggest that the effectiveness of compact scene memories depends not only
on capacity (i.e.\ how much information they can store), but also on whether the scene representation and
renderer share a stable geometric relation.

\end{abstract}

\section{Introduction}
\label{sec:introduction}

Visual world models require a persistent internal state that can integrate
observations and support predictions under changing viewpoints. Ideally, this
state should preserve what has already been observed while remaining reusable
for many future queries, rather than requiring the renderer to revisit an
ever-growing history of inputs. We study this problem through posed novel view
synthesis (NVS), where a model receives several  images of a static
scene and must render the scene from unseen camera poses. Although NVS omits dynamics,
actions, and planning, it provides a controlled setting in which we can isolate a
central requirement of visual world models, which is geometric consistency: predictions from different viewpoints should remain compatible with the same underlying 3D scene.

Recent feed-forward approaches in NVS can synthesize novel views without per-scene
optimization \citep{lvsm,svsm,lagernvs}, but their internal representations
expose an important trade-off. We follow the taxonomy introduced by \cite{lagernvs}:
\begin{itemize}
    \item In a \emph{highway} encoder--decoder, the
renderer directly attends to observation-derived features. Each feature
retains its source image, patch location, and camera provenance, supporting
strong reconstruction quality but causing the stored representation and
decoder-visible context to grow with the number of observations.
    \item A fixed \emph{bottleneck} instead aggregates a variable number of context
features into a bounded set of target-independent scene tokens. Its memory
size can remain constant as observations are added, and the encoded state can
be reused for many target views or downstream tasks.
\end{itemize}
Bottleneck models are
attractive as compact world representations \citep{scenetok}, but
bottleneck representations often underperform highway methods~\citep{lagernvs, svsm}.

We investigate whether this performance gap between highway and bottleneck
approaches is caused only by information compression, or also by the loss of
an explicit geometric relation between the scene representation and the
renderer. Compression is an obvious source of error: a small token set must
summarize many image patches. Yet a highway provides another advantage: its
features form a view-anchored `observation cache', allowing target
rays to interact directly with source-view features, either through learned attention or through explicit geometry-aware attention \citep{gta,prope,ucpe}. Conventional bottlenecks can also condition context
and target features on camera geometry. Once the writer aggregates
observations into scene tokens, however, they have no declared
camera, 3D position, or spatial support: the writer and renderer must therefore learn a compatible convention for where information should be stored and from which slots it should be retrieved. 

\begin{figure}
    \centering
\includegraphics[width=0.7\linewidth]{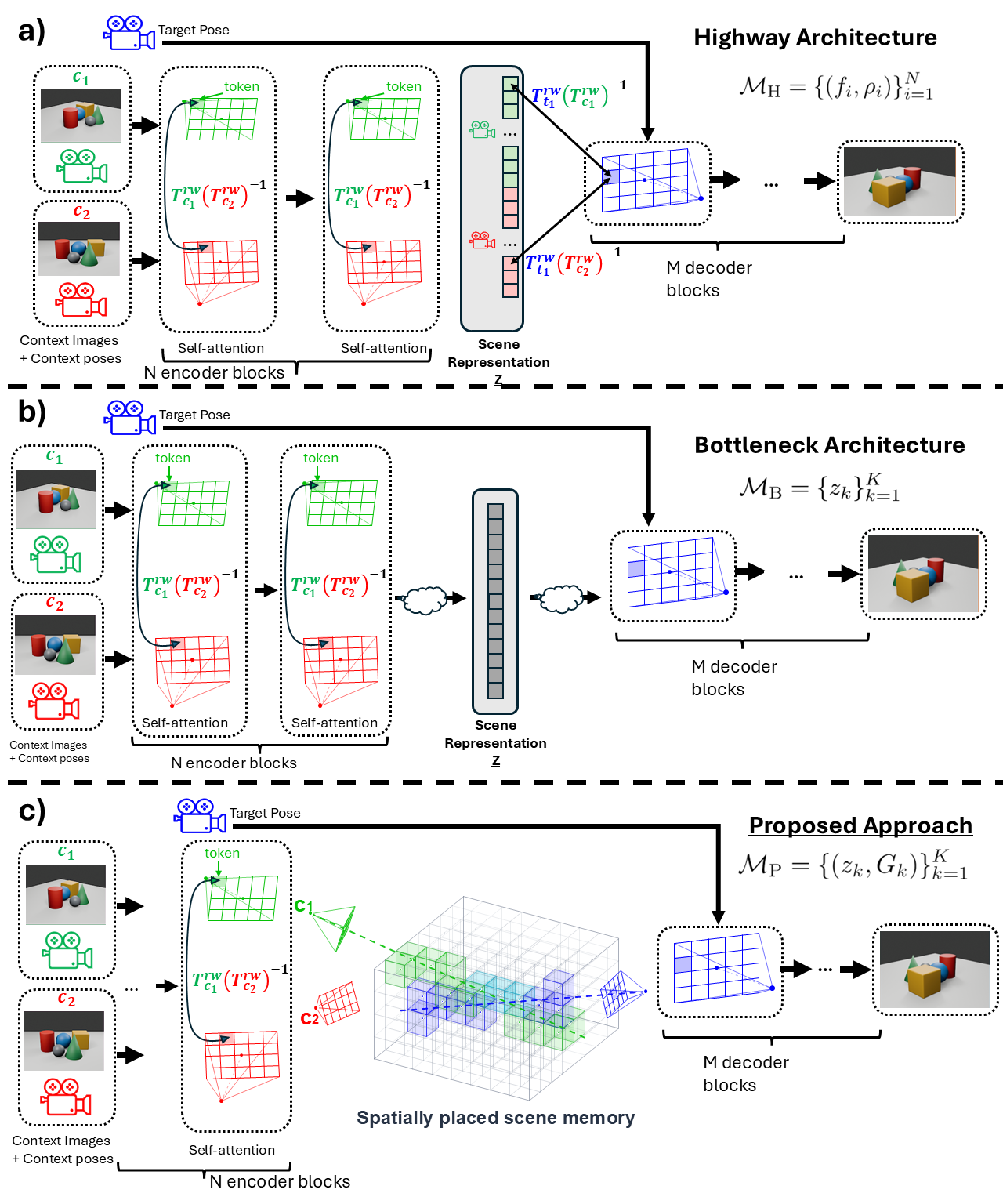}
\caption{
Visual overview of the three scene-memory interfaces.
(a) A highway preserves view-anchored context features and their camera
provenance through the renderer.
(b) A fixed bottleneck compresses observations into a bounded set of
unstructured scene tokens, removing a direct geometric relation between
memory slots and camera rays.
(c) Our spatially placed bottleneck assigns each token a fixed 3D address
and uses camera rays to guide both memory writes and target-view reads.
The grid defines spatial extent for latent tokens and is not rendered explicitly.
}
    \label{fig:vis_abstract}
\end{figure}

In our experiments, we first use a scaled-down SVSM model~\citep{svsm} to compare a direct
feature highway with fixed bottlenecks containing $K$ unstructured scene tokens.
On CLEVR-TR, the bottleneck remains below the highway and improves only modestly as $K$ increases, suggesting that adding unstructured
capacity alone does not close the observed reconstruction gap. We observe the same poor scaling in an
architecture akin to SceneTok~\citep{scenetok}, where the unstructured baseline remains near $32$ dB as its memory
grows from $K{=}32$ to $K{=}500$. Motivated by this observation, we 
introduce the spatially-placed bottleneck illustrated in
Figure~\ref{fig:vis_abstract}(c). Each latent slot is paired with a fixed 3D region
within a predefined scene volume, and a deterministic relation measures the
compatibility between each context or target patch-centre ray and each cell.
This parameter-free relation is added as a soft bias to both sides of the
bottleneck: the writer routes context observations towards geometrically-compatible cells,
while the renderer retrieves information from cells
compatible with each target ray. The learned memory remains a flat token
tensor, and the cells act only as a deterministic geometric bias rather
than as voxels or explicit scene primitives.

Introducing this shared geometric
interface substantially changes how the model uses additional capacity: in the compact model, spatial placement improves performance as $K$ increases and outperforms the unstructured baseline by 3.04 dB at $K=500$, without adding learned parameters. Relaxing the spatial receptive-field margin progressively reduces
reconstruction quality towards the unstructured baseline, supporting spatial routing as an active mechanism behind the improvement. Furthermore, masking geometry-selected groups of placed tokens produces
localized changes in the corresponding scene regions. Finally, on MultiShapeNet, spatial placement improves six matched model-scale and memory-capacity configurations by 0.70--1.08 dB. Together, these results indicate that compact scene memory
depends not only on its nominal capacity, but also on whether the writer and
renderer share a stable geometric organization.

Our contributions are:
\begin{itemize}
    \item We introduce a spatially-placed latent bottleneck architecture. Each
    latent token is assigned a fixed 3D cell, and the same parameter-free
    ray-to-cell relation guides both writing observations into memory and
    reading memory for target views. This adds no learned parameters. Masking
    groups of tokens associated with a selected 3D region produces changes
    concentrated in the corresponding part of the rendered image, showing
    that the learned memory has a spatially-interpretable organization.

    \item We show that spatial placement makes additional memory capacity more
    useful. On CLEVR-TR, the performance of the spatially placed model improves
    steadily as $K$ increases from $32$ to $500$, while the unstructured baseline
    remains relatively flat. On a larger $K{=}500$ model, spatial placement
    improves mean-scene PSNR by $3.04$ dB across three matched training seeds.
    On MultiShapeNet, a spatially-placed variant improves six
    matched model-scale and memory-capacity configurations by
    $0.70$--$1.08$ dB.
\end{itemize}

\section{Related Work}
\label{sec:related-work}

\paragraph{Feed-forward NVS and compact scene memories.}
Recent feed-forward novel-view-synthesis models \citep{lvsm,svsm,lagernvs} predict unseen views directly
from posed observations, avoiding the scene-specific optimisation required by
classical neural rendering pipelines. Following the
taxonomy used by LagerNVS~\citep{lagernvs}, fully neural NVS architectures can be broadly
separated into decoder-only, highway encoder--decoder, and bottleneck
encoder--decoder models. Decoder-only architectures create a target-specific representation:
context and target features must be processed again for each requested view. Highway encoder--decoders, including 
SVSM~\citep{svsm}, SRT \citep{srt} and LagerNVS~\citep{lagernvs}, keep all encoded context-image features and render new
views by attending to them directly. Their representation therefore grows with the number of
observations, but every feature remains tied to a known image patch and camera ray.
Bottleneck models instead compress all observations into a fixed set of $K$ scene tokens,
independent of the number of context views.
This provides bounded, reusable memory, but introduces compression and removes the direct
geometric association between individual memory tokens and the observations from which they
were produced. We study whether this missing relation, rather than capacity alone, contributes
to the performance gap between the two architectures. Earlier examples include fixed-memory variants of encoder--decoder NVS models~\citep{svsm}, while SceneTok~\citep{scenetok} 
explicitly constructs a compact scene-token representation that supports both novel-view
rendering and generative modelling.

\paragraph{Spatial representations and geometry-aware attention.}
Geometry can enter a view-synthesis model either through the scene
representation or the interactions between its features. Spatially grounded representations, including neural radiance fields ~\citep{nerf} and 3D Gaussian splats~\citep{3dgs} associate
scene content with locations in a shared world coordinate system and render
each target view through a geometrically-defined image-formation process.
This provides a strong relation between the representation
and the target camera, but also commits the model to a particular scene
parameterisation and renderer. Although feed-forward reconstruction methods
can amortise the construction of these representations, their outputs remain
tied to spatial fields or primitives.

Fully neural models can encode geometry either by conditioning image tokens
on camera information, such as rays or Pl\"ucker coordinates
\citep{scenetok}, or by introducing relative geometry directly into attention.
CaPE~\citep{cape}, GTA~\citep{gta}, PRoPE~\citep{prope},
UCPE~\citep{ucpe}, and RayRoPE~\citep{rayrope} encode relationships between
cameras, rays, or local coordinate frames during multi-view interactions.
Such operators are naturally defined when both interacting features have
identifiable geometric endpoints, as in highway architectures where features
retain their source-view and patch provenance. In a fixed bottleneck, however,
a scene token may aggregate several observations and therefore has no unique
camera, image location, or spatial support. Our method complements existing
camera encodings by assigning each latent slot a persistent 3D address and
relating context and target rays to that address. The grid is not rendered
explicitly; it provides only a geometric interface for writing to and reading
from learned latent memory.

\section{Method}
\label{sec:method}

\paragraph{From view-anchored features to spatially-placed memory.}
Let
$\mathcal{C}=\{(X_j,\pi_j)\}_{j=1}^{C}$ denote $C$ context images $\{X_j\}$ and cameras $\{\pi_j\}$. An image encoder divides each image into $P$ patches,
producing $N=CP$ features $\{f_i\}_{i=1}^{N}\subset\mathbb{R}^{D_f}$. The camera and centre of
patch $i$ define a positive half-ray
$\rho_i=(o_i,r_i)$, where $o_i,r_i\in\mathbb{R}^{3}$.

A highway encoder--decoder retains all view-anchored features. A fixed
bottleneck instead aggregates them into $K$ target-independent scene tokens
$z_k\in\mathbb{R}^{D}$. We distinguish the three interfaces as
\begin{equation}
\begin{aligned}
\mathcal{M}_{\mathrm{H}}
    &= \{(f_i,\rho_i)\}_{i=1}^{N}, \\
\mathcal{M}_{\mathrm{B}}
    &= \{z_k\}_{k=1}^{K}, \\
\mathcal{M}_{\mathrm{P}}
    &= \{(z_k,G_k)\}_{k=1}^{K}.
\end{aligned}
\label{eq:memory_interfaces}
\end{equation}
Here, $\mathcal{M}_{\mathrm{H}}$ is the highway,
$\mathcal{M}_{\mathrm{B}}$ the unstructured bottleneck, and
$\mathcal{M}_{\mathrm{P}}$ our spatially-placed bottleneck, with $G_k$ defined below. Placement does not
recover the source-view provenance discarded by the writer. Instead, it gives
each memory token a shared world-space address to which all context views can
write and from which all target views can read.

\paragraph{Spatial cell supports.}
Each memory token $z_k$ is assigned a fixed axis-aligned cell $G_k$
with centre $\mu_k\in\mathbb{R}^3$ and half-size vector
$h=(h_x,h_y,h_z)$. On CLEVR-TR, cells uniformly partition the fixed
box $x,y\in[-4,4]$, $z\in[0,1.4]$ in absolute world coordinates,
shared across scenes. For $K=32,108,256,500$, the respective grid
dimensions $(n_x,n_y,n_z)$ are $4\times4\times2$,
$6\times6\times3$, $8\times8\times4$, and $10\times10\times5$. The learned memory remains a flat
$K\times D$ tensor: the cell geometry is stored separately,
adds no learned parameters, and is not rendered explicitly.

\paragraph{Single-ray cell compatibility.}
Our approach uses the same geometric relation in the writer and reader.
Each image patch $u$ is represented by one centre ray
$(o_u,r_u)$. Let $H=\operatorname{diag}(h_x,h_y,h_z)$ contain the half-sizes of a grid cell.
A uniform distribution over this cell has covariance $HH^\top/3$; we
therefore define
\begin{equation}
A = \frac{H}{\sqrt{3}}.
\end{equation}

We transform the ray into the normalized coordinates of cell $k$ and measure
its distance from the cell centre:
\begin{equation}
\begin{aligned}
y_{u,k}
&= A^{-1}(o_u-\mu_k), \\
v_{u,k}
&= A^{-1}r_u, \\
\tau_{u,k}^{\star}
&=
\max\!\left(
0,
-\frac{
    y_{u,k}^{\mathsf{T}}v_{u,k}
}{
    \max\!\left(
        \lVert v_{u,k}\rVert_2^2,
        \varepsilon
    \right)
}
\right), \\
d_{u,k}^{2}
&=
\left\lVert
y_{u,k}+\tau_{u,k}^{\star}v_{u,k}
\right\rVert_2^2 .
\end{aligned}
\label{eq:ray_cell_distance}
\end{equation}
Here, $\varepsilon>0$ is a numerical stabilizer. Normalization by $A$
accounts for the extent of each cell, so the same world-space displacement
constitutes a larger mismatch for a smaller cell. The constraint
$\tau_{u,k}^{\star}\geq0$ prevents matches to the part of the corresponding
line behind the camera. The quantity~$d_{u,k}^{2}$ measures geometric proximity; it is not
a visibility, occlusion, or depth-ordering model.

\paragraph{Writer and reader routing.}
Let $i$ index context patches and $q$ index target patches. In the writer,
memory tokens are queries and context patches are keys/values. We therefore
compare context rays separately for each cell. In the reader, target patches
are queries and memory cells are keys/values, so we compare cells
separately for each target ray:
\begin{equation}
\begin{aligned}
\delta^{\mathrm{W}}_{k,i}
&=
\sqrt{
d_{i,k}^{2}
-
\min_{i'}d_{i',k}^{2}
}, \\
\delta^{\mathrm{R}}_{q,k}
&=
\sqrt{
d_{q,k}^{2}
-
\min_{k'}d_{q,k'}^{2}
}.
\end{aligned}
\label{eq:relative_mismatch}
\end{equation}
The best-matching key in every attention row has
zero mismatch, while less geometrically-compatible keys receive progressively
larger values.
We convert either mismatch into a soft additive attention-logit bias:
\begin{equation}
b(\delta,m)
=
-\min\!\left(
\frac{1}{2}
\left[
\max(\delta-m,0)
\right]^2,
20
\right),
\label{eq:spatial_bias}
\end{equation}
where $m\geq0$ is a 
spatial receptive field margin. If
$a^{\mathrm{W}}_{k,i}$ and $a^{\mathrm{R}}_{q,k}$ denote the ordinary
pre-softmax content-attention logits, the routed logits are
\begin{equation}
\begin{aligned}
\widetilde{a}^{\mathrm{W}}_{k,i}
&=
a^{\mathrm{W}}_{k,i}
+
b\!\left(
\delta^{\mathrm{W}}_{k,i},
m
\right), \\
\widetilde{a}^{\mathrm{R}}_{q,k}
&=
a^{\mathrm{R}}_{q,k}
+
b\!\left(
\delta^{\mathrm{R}}_{q,k},
m
\right).
\end{aligned}
\label{eq:routed_logits}
\end{equation}

Pairs with $\delta\leq m$ receive no geometric penalty, while larger
mismatches are penalized quadratically. The bias is shared across attention
heads and remains finite, so all keys remain available to content attention.
Small values of $m$ favour rays closer to memory cells, and penalize distant cells.


The margin $m$ is a fixed hyperparameter for each grid, set before reconstruction training. The grid layouts and more margin information are listed in Appendix~\ref{app:margin}, and Section~\ref{sec:mechanism} reports the sensitivity to $m$. In our SceneTok experiments, removing the geometric bias recovers the unstructured bottleneck.

\paragraph{SceneTok-style instantiation.}
A separately trained, frozen image codec maps context images to camera-conditioned latent patches,
and a transformer writer compresses them into $K$~scene tokens. A
rectified-flow renderer repeatedly reads this memory using target patches as
queries, after which a frozen image decoder reconstructs RGB. At fixed $K$,
the unstructured and spatially-placed models have identical learned components
and parameter counts; they differ only in the deterministic writer and reader
biases.

\section{Experiments}
\label{sec:experiments}

We test whether the performance gap between highway and fixed-bottleneck NVS
models is caused only by information compression, or also by the absence of
an explicit geometric relation between the scene memory and the renderer. We
first establish that unstructured bottlenecks scale poorly relative to a direct
feature highway in a scaled-down SVSM model, and observe the same behaviour in
a SceneTok-style architecture. We then test whether spatially placing the
SceneTok-style memory tokens makes additional bottleneck capacity more useful.
Locality and token-masking experiments examine whether the resulting gains are
caused by the proposed spatial routing mechanism, while MultiShapeNet provides
cross-dataset validation.

\subsection{Experimental setup}
\label{sec:experimental-setup}

\paragraph{CLEVR-TR.}
Our CLEVR-TR \citep{gta, clevr} experiments use 18,000 training, 2,000 validation, and 1,000 test scenes. Each scene contains five $144\times192$ views. Unless stated otherwise,
a task uses two context views and one target view. At test time we exhaustively evaluate all 30 choices of two context views and a distinct target view per scene, giving 30,000 tasks.

For the SceneTok-style experiments, a frozen image codec with downsampling factor of 8 maps each
image to an $18\times24$ latent grid. Models are trained with rectified flow
and evaluated using 25 Euler steps, with a fixed initial noise sample for each
task. We compute mean-scene PSNR by first averaging task-level PSNRs within each scene, then averaging across scenes. Error bars show the standard deviation across 3 training seeds. 

\paragraph{MultiShapeNet.}
We additionally evaluate the placement principle on MultiShapeNet
\citep{srt}, a substantially more varied synthetic benchmark than CLEVR-TR.
We use parameter-matched unstructured and spatially-placed models to test
whether the observed placement benefit transfers across dataset, model scale,
and memory capacity.

\paragraph{Model configurations.}
Our controlled SceneTok-style model preserves the encode-once/render-many structure of SceneTok, including learned scene queries, a transformer writer, a fixed-width scene memory, and a rectified-flow renderer. The compact model used for the capacity and locality experiments has model width $128$, four attention heads, three writer blocks, six renderer blocks, memory width $64$, and one local refinement block. Models are trained for $75{,}000$ steps. The larger $K=500$ model uses width $192$, six attention heads, four writer blocks, eight renderer blocks, memory width $64$, and one local refinement block. More information about training and models can be found in Appendix \ref{app:model_details}.

\subsection{Does a larger bottleneck recover the performance of the highway?}
\label{sec:highway-bottleneck}

\begin{figure}[t]
    \centering
    \includegraphics[width=0.6 \linewidth]
    {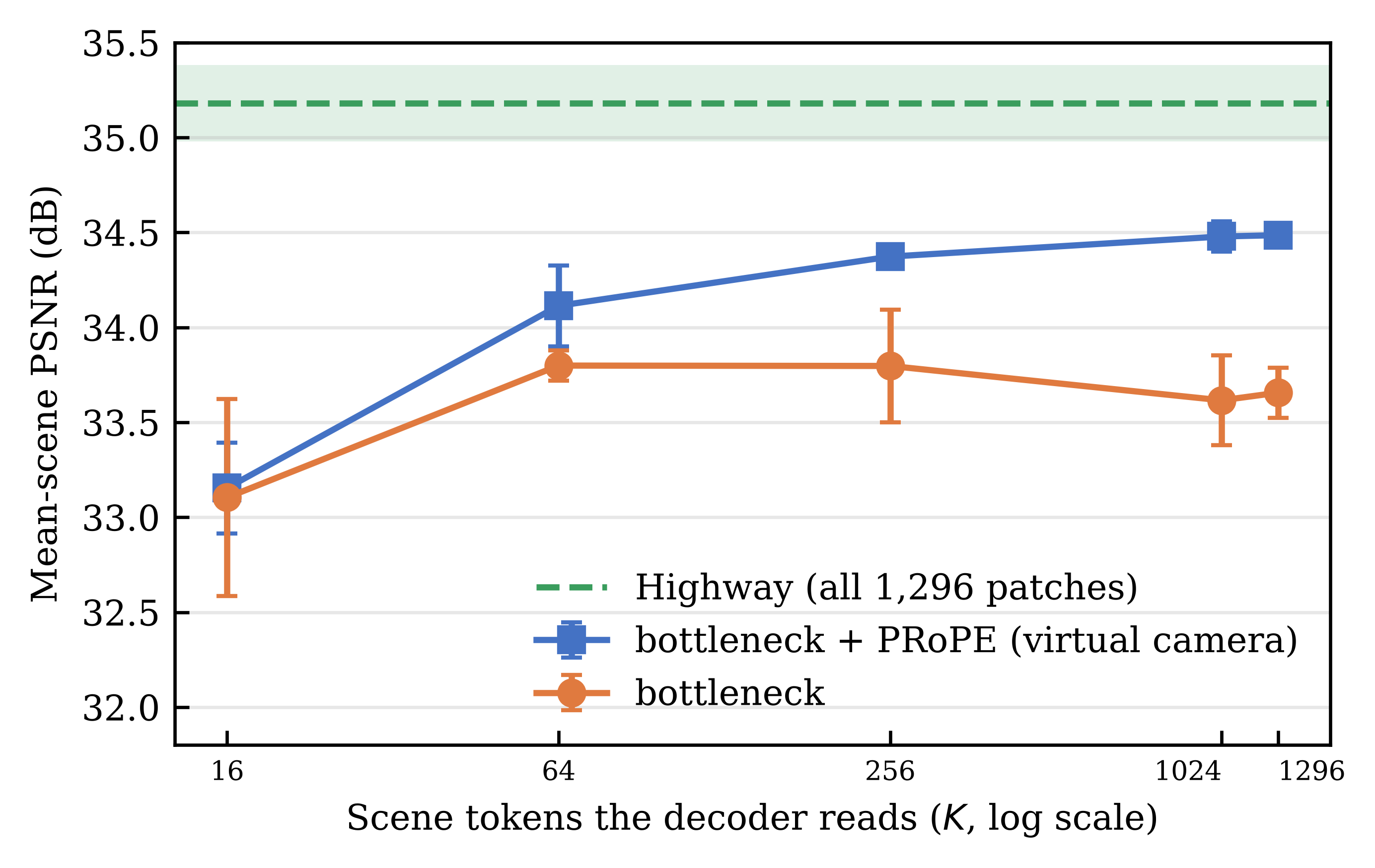}
    \caption{
    Scaled-down SVSM on the CLEVR-TR dataset. Means over three training seeds; error bars and the shaded band show $\pm1$ standard deviation.
    }
    \label{fig:highway-bottleneck}
\end{figure}

Before introducing spatial placement, we ask whether adding scene tokens closes the gap between a fixed bottleneck and a highway architecture. We study this using a scaled-down SVSM~\citep{svsm} (details in Appendix \ref{app:model_details}). The highway (green in Figure~\ref{fig:highway-bottleneck}) cross-attends to all $1{,}296$ encoded context patches, and PRoPE~\citep{prope} is used in self- and cross-attention. The bottleneck (orange) builds on the highway architecture and inserts a single linear layer between encoder and decoder that maps the $1{,}296$ patch tokens to $K$ memory tokens; PRoPE remains only in self-attention. In bottleneck + PRoPE (blue), all memory tokens share one virtual camera, so PRoPE can also be used in cross-attention.

The bottleneck improves from $33.10\pm0.52$ dB at $K{=}16$ to $33.80\pm0.08$ dB at $K{=}64$, then saturates: at $K{=}1296$, where the linear writer could pass every patch through unchanged, it reaches $33.66\pm0.13$ dB, $1.5$ dB below the highway ($35.18\pm0.20$ dB). The virtual camera recovers part of this gap ($34.49\pm0.01$ dB at $K{=}1296$) but still leaves $0.7$ dB. In this setting, adding tokens alone does not recover the direct feature path, even when the memory holds as many tokens as the highway reads, consistent with the findings of~\cite{lagernvs} and \cite{svsm}.

This leads to our central question: is the bottleneck limited only by compression, or also by how its memory is organized and accessed? We test this directly in a SceneTok-style architecture, where the unstructured and spatially-placed variants have identical learned components and parameter counts at each $K$.

\subsection{Spatial placement makes additional capacity useful}
\label{sec:capacity-placement}

The scaled-down SVSM experiment in Figure~\ref{fig:highway-bottleneck} shows that increasing the size of an unstructured
bottleneck provides only modest gains. We now test whether additional capacity
becomes more useful when the memory has an explicit spatial organization. For
this experiment, we use a scaled-down SceneTok-style model
\cite{scenetok}, an architecture designed as a scene-token
bottleneck. We compare an unstructured memory $\mathcal{M}_{\mathrm{B}}$ with our
spatially placed memory $\mathcal{M}_{\mathrm{P}}$ across
$K{=}32$--$500$. At each $K$, both variants have the same learned architecture
and parameter count; they differ only in the spatial routing used to write to
and read from the memory.


\begin{figure}
    \centering
    \includegraphics[width=1.0\linewidth]{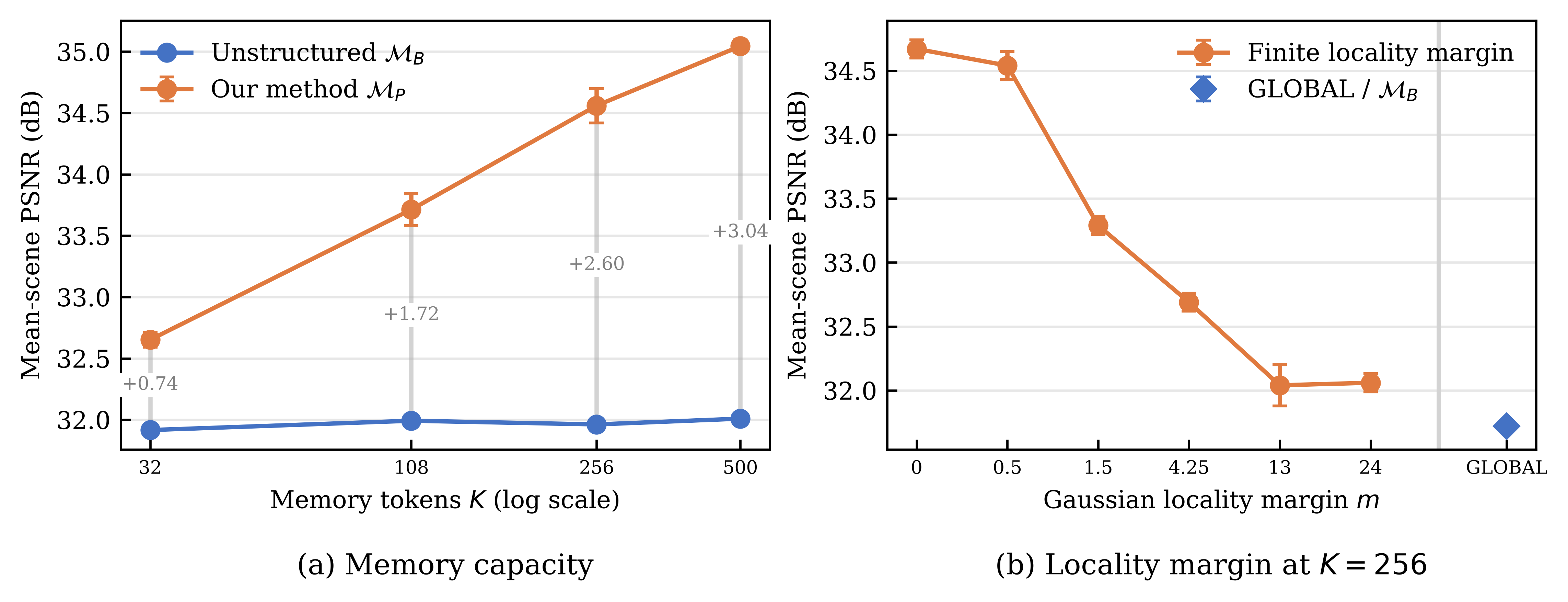}%
    \caption{a) Capacity scaling in the compact SceneTok-style model. The unstructured baseline remains near $32$ dB as the number of memory tokens increases, whereas the spatially placed model improves steadily. Error bars for the spatially placed model show the standard deviation across three training seeds; the unstructured curve contains one seed. Labels show the difference between the displayed curves. b) At $K=256$, weakening routing locality reduces reconstruction
    quality towards the unstructured \textsc{Global} baseline. Error bars show
    the standard deviation over three training seeds.}
    \label{fig:fig_2_3}
\end{figure}

Figure ~\ref{fig:fig_2_3}(a) shows that the two representations use additional
capacity very differently. Increasing the unstructured memory from $K{=}32$ to
$K{=}500$ changes mean-scene PSNR only from $31.92$ to $32.01$ dB. In
contrast, the spatially-placed model improves from $32.65$ to
$35.05$ dB. At $K{=}500$, the difference from spatial placement
reaches $3.04$ dB. These results support our central hypothesis: additional
memory tokens become substantially more useful when they provide a shared 3D
relation for writing observations and rendering target views.

Increasing $K$ also refines the spatial grid and changes the routing
margin. This sweep therefore evaluates the scaling of the complete
spatially-placed representation, rather than isolating the effect
of token count alone. We confirm the placement benefit separately on a larger $K{=}500$ backbone using three
matched seeds. Spatial placement improves mean-scene PSNR from
$34.16\pm0.18$ to $37.81\pm0.08$ dB (an improvement of 3.65 dB), reduces pooled MSE by $54.36\%$, and
improves 29,828 of the 30,000 test tasks after averaging paired differences
across seeds.

\paragraph{Where does the improvement occur?}
Using the CLEVR segmentation masks, we find that the improvement is
concentrated on scene structure rather than the visually simple background.
Object foreground occupies only $10.39\%$ of pixels but accounts for
$65.78\%$ of the total squared-error reduction. Object boundaries, an
overlapping subset of the foreground, occupy $5.41\%$ of pixels but account
for $50.44\%$ of the reduction.

\subsection{Ablating spatial routing}
\label{sec:mechanism}

At $K=256$, we vary the spatial receptive-field margin $m$, which controls how strongly attention favours cells near each camera ray.
Increasing $m$ weakens this prior and reduces mean-scene PSNR from
$34.67\pm0.07$ dB at $m=0$ to approximately $32.04$ dB at the largest
finite margins, approaching the $31.72\pm0.03$ dB \textsc{Global} baseline
without geometric routing shown in Figure~\ref{fig:fig_2_3}(b). 


We additionally probe the spatial organization of the learned memory
by excluding selected groups of memory tokens from reader attention
during rendering. We measure localization as the fraction of total
absolute RGB difference between masked and unmasked renders that
falls inside the selected object's segmentation mask. Masking tokens
associated with the object's 3D location concentrates $52.6\%$ of
this change inside the object, compared with $8.4\%$ for
count-matched random cells and $2.6\%$ for distant cells.
This supports a spatial association between learned content and
its assigned cells, without implying one-token--one-object
disentanglement or explicit 3D reconstruction.

\subsection{Cross-dataset validation on MultiShapeNet}
\label{sec:msn}

We further evaluate spatial placement on the more varied MultiShapeNet
benchmark using parameter-matched models at two scales and three memory
capacities, trained for $150{,}000$ iterations on $20\%$ of the training data.

\begin{table}[H]
\centering
\caption{MultiShapeNet PSNR gain in dB from spatial placement over the
parameter-matched unstructured baseline.}
\label{tab:msn}
\small
\setlength{\tabcolsep}{5pt}
\begin{tabular}{lccc}
\toprule
Model scale & $K=600$ & $K=864$ & $K=1944$ \\
\midrule
$\sim$40M & $+0.806$ & $+0.861$ & $+1.083$ \\
$\sim$83M & $+0.702$ & $+0.876$ & $+1.080$ \\
\bottomrule
\end{tabular}
\end{table}

All six spatially placed variants outperform their parameter-matched
unstructured baselines, with gains ranging from $0.70$ to $1.08$ dB. The
improvement is observed at both model scales and across all tested memory
capacities, suggesting that the placement benefit is not specific to
CLEVR-TR or to a single model configuration.

\section{Conclusion}
\label{sec:conclusion}

We asked whether the performance gap between highway and fixed-bottleneck NVS
models is caused only by compression, or also by the loss of an explicit
geometric relation between scene memory and the renderer. On CLEVR-TR,
spatial placement makes additional memory capacity substantially more useful
and improves mean-scene PSNR by $3.65$ dB on the larger $K=500$ model.
All six matched MultiShapeNet configurations similarly improve by
$0.70$--$1.08$ dB, while locality and masking experiments indicate that the
model actively uses the introduced spatial organization. These results suggest
that compact scene memory depends not only on capacity, but also on how stored
information is organized and accessed. Our study is limited to static
synthetic scenes and fixed world-aligned layouts, and does not recover explicit
geometry, visibility, or object-level structure. Furthermore, our evaluation measures reconstruction quality and spatial locality; it does not directly quantify cross-view geometric consistency. Future work should extend spatially-organized memory to real and dynamic scenes and investigate adaptive
layouts for longer-horizon world models.

\bibliographystyle{plainnat}
\bibliography{placing_the_bottleneck_refs}

\newpage
\appendix

\renewcommand{\thefigure}{S\arabic{figure}}
\renewcommand{\thetable}{S\arabic{table}}
\renewcommand{\theequation}{S\arabic{equation}}
\setcounter{figure}{0}
\setcounter{table}{0}
\setcounter{equation}{0}
\renewcommand{\theHfigure}{S\arabic{figure}}
\renewcommand{\theHtable}{S\arabic{table}}
\renewcommand{\theHequation}{S\arabic{equation}}

\begin{center}
  {\LARGE\bf Supplementary Material} 
\end{center}

\section{Model details}
\label{app:model_details}

\paragraph{Scaled-down SVSM (Section~\ref{sec:highway-bottleneck}).}
Our model is a small reimplementation of SVSM~\citep{svsm}, based on the released code. Images of resolution $144\times192$ are split into $8\times8$ patches, giving $18\times24=432$ tokens per view and $1{,}296$ context tokens per task; every context and target token is conditioned on the Pl\"ucker coordinates of its
pixel rays. The encoder has three transformer blocks of self-attention over all context tokens. Decoder has three transformer blocks as well, and each block applies self-attention over target tokens and cross-attends to the scene representation. For SVSM, the renderer is deterministic, and MLP head maps target tokens to RGB patches. All models use width $256$, four attention heads and MLP ratio $4$, with PRoPE~\citep{prope} in encoder and decoder self-attention. The highway has $5.95$M parameters.

\paragraph{Training and evaluation of SVSM :} 
All models are trained for $150{,}000$ steps on an MSE loss with AdamW (learning rate $4\times10^{-4}$, $\beta=(0.9,0.95)$, weight decay $0.05$), $3{,}000$ warm-up steps followed by cosine decay, gradient clipping at $1.0$, and bf16 precision. Each batch holds $8$ sets of context views, each rendered from two target views. We train each model with three seeds and evaluate it on all $2{,}000$ validation scenes, using every choice of three context views and one distinct target view ($20$ tasks per scene, $40{,}000$ in total), and
report mean-scene PSNR.

\paragraph{Scaled-down SceneTok (Sections \ref{sec:capacity-placement} - \ref{sec:mechanism}) : } 
We use a scaled down version of SceneTok based on the released code. We use a downsampling factor of $8$ which maps $144\times192$ image to $18\times24$ latent grid with $8$ channels. We use two context views which gives $864$ context tokens. Similarly to SceneTok, a writer compresses the camera-conditioned context tokens into $K$ learned scene queries, stored as $K \times 64$ memory. A rectified-flow transformer renderer reads this memory with target tokens as queries, and the frozen decoder maps the predicted latent to RGB. We firstly trained an autoencoder on CLEVR to obtain frozen decoder. The compact model has width $128$, four attention heads, three writer and six renderer blocks ($6.31$--$6.37$M parameters, $4.22$--$4.28$M trainable, depending on $K$). The larger $K=500$ model has width $192$, six heads, four writer and eight renderer blocks ($14.44$M parameters, $12.35$M trainable). At fixed $K$, the unstructured and spatially placed variants have identical parameters. All models are trained for 75,000 steps with batch size of 128, AdamW optimizer, warmup and gradient clipping. The loss is rectified-flow loss. We evaluate the final checkpoints on all $1,000$ test scenes with all $30$ different tasks per scene.    

\section{Grid layouts and margins}
\label{app:margin}

\paragraph{CLEVR-TR} All grids uniformly partition the same world-aligned volume of $[-4,4]\times[-4,4]\times[0,1.4]$. We chose this from the training set to enclose all scene objects. The grids were chosen so the cell shape is the same for every $K$ and increasing $K$ only makes the cells smaller. Table \ref{tab:margins} lists the grid, cell size, and chosen margin $m$ for each $K$. These are configurations of the spatially-placed models in Figure \ref{fig:fig_2_3}(a). The larger $K=500$ model uses the same grid and margin as the compact $K=500$ model. 

\begin{table}[h]
\centering
\caption{Grid layouts and margins on CLEVR-TR.}
\label{tab:margins}
\small
\begin{tabular}{rccc}
\toprule
$K$ & Grid & Cell size & $m$ \\
\midrule
32  & $4\times4\times2$   & $2.00\times2.00\times0.70$ & 0.531 \\
108 & $6\times6\times3$   & $1.33\times1.33\times0.47$ & 0.719 \\
256 & $8\times8\times4$   & $1.00\times1.00\times0.35$ & 0.906 \\
500 & $10\times10\times5$ & $0.80\times0.80\times0.28$ & 1.125 \\
\bottomrule
\end{tabular}
\end{table}

\paragraph{MultiShapeNet.}
The grids for $K=600$, $864$, and $1944$ are $10\times10\times6$, $12\times12\times6$, and $18\times18\times6$, uniformly partitioning the volume $[-6,6]\times[-6,6]\times[-5,3]$. Similarly, the volume was chosen from training to cover all objects. The MultiShapeNet models use the same placed memory and a parameter-free soft bias on both writes and reads. We used however an older version of the geometric bias in these runs, which is based on the frustum of each patch instead of the distance to its centre ray. We model each cell as a Gaussian, and the bias is the log-probability that it lies inside the patch frustum. It is clipped to [-20, 0].  Cells inside the frustum, therefore receive almost no penalty, while outside they receive larger penalty until -20. 

\section{Implementation details}
\label{app:impl}

\paragraph{MultiShapeNet details} 

Table~\ref{tab:msn_absolutevals} reports the absolute values behind Table~\ref{tab:msn}. We train on 200,000 MultiShapeNet scenes (out of the 1 million available) for 150,000 steps with a batch size of 64, which is much shorter than the 4 million steps used in prior work on this dataset~\citep{gta}. All values are mean-scene PSNR on the 4,093 scenes of the validation split, and measured at the final training step. Each configuration was trained with a single seed, so we do not report variability. Each task uses five context views. As mentioned in Appendix~\ref{app:margin}, these runs use an older version of the geometric bias. If the frustum of a patch does not intersect the volume at all, all cells receive the same clipped bias ($-20$), and attention for that patch reduces to that of the unstructured model.

\begin{table}[h]
\centering
\caption{MultiShapeNet mean-scene PSNR (dB) on the validation split, one
training seed per configuration.}
\label{tab:msn_absolutevals}
\small
\begin{tabular}{llccc}
\toprule
Model scale & Memory & $K=600$ & $K=864$ & $K=1944$ \\
\midrule
$\sim$40M & Unstructured     & 19.43 & 19.54 & 19.59 \\
$\sim$40M & Spatially placed & 20.24 & 20.41 & 20.68 \\
\midrule
$\sim$83M & Unstructured     & 19.89 & 19.94 & 19.98 \\
$\sim$83M & Spatially placed & 20.60 & 20.81 & 21.06 \\
\bottomrule
\end{tabular}
\end{table}

\section{Locality of tokens}
\label{sec:locality}
This section shows rendered examples of the token-masking experiment of
Section~\ref{sec:mechanism}. The reader and writer route each token to a fixed
cell of a 3D grid over the scene, so each token should store the content of
its own region of the scene. We test this by hiding selected tokens from the
renderer and observing what changes in the rendered image.

\begin{figure}
    \centering
    \includegraphics[width=1.0\linewidth]{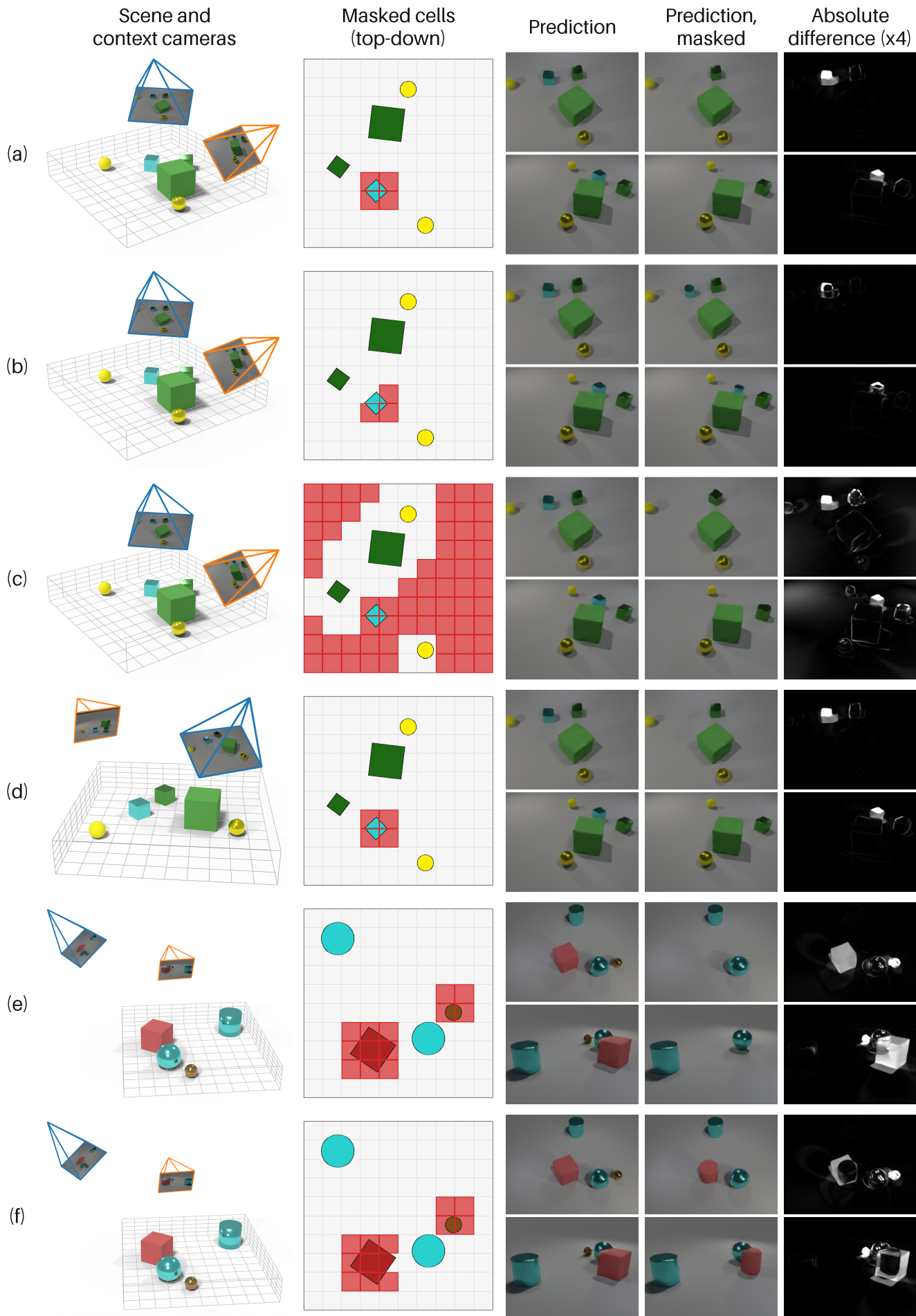}
    \caption{Token masking experiments for our proposed method: see appendix section \ref{sec:locality}.}
    \label{fig:tokens}
\end{figure}

\paragraph{Experiment setup.} We use the $K=500$ model, whose tokens form a $10 \times 10 \times 5$ grid: seen from above, each grid column holds five tokens stacked in a column. For simplicity, we always mask a whole column, so the masked tokens can be shown on a $10 \times 10$ top-down grid. A token is maksed by excluding it from reader attention: when rendering a target view, rays can no longer read from it, while all other tokens remain unchanged. We compare the prediction from the full memory with the prediction when using memory with masked tokens. Unless stated otherwise, we render the two context views. We use two scenes from the test set: scene A in rows (a)--(d) and scene B in rows (e) and (f) of Figure~\ref{fig:tokens}.

\paragraph{Results} 
The results for our structured model can be seen in Figure \ref{fig:tokens}.

\begin{itemize}
    \item \textbf{Removing an object (a)} : We mask 20 tokens in the region where the cyan cube should be. As a result, the cyan cube is removed from the scene and the model fills the gap with floor.
    \item \textbf{Restoring one column (b).} We restore one of the columns from experiment (a). As a result the object is brought back at the correct position, but rendered as wrong geometry ( cylinder rather than a cube).
    \item \textbf{Masking most of the memory (c).} We replace 315 of the 500 tokens, which are not near any objects. Masking this many tokens from attention leaves rays with no nearby tokens to read and produce artefacts, so here we instead replace
    each masked token with the token of the nearest empty cell at the same
    height. Although "removing" 63\% of the cells, the scene did not change significantly. 
    \item \textbf{Different context views (d).} We repeat (a) with the memory
    written from two other context views, and render the same views as in
    (a), which this memory has not seen. The cube is again removed, and the
    rest of the image is unchanged.
    \item \textbf{Revealing an occluded object (e).} In scene B, we mask the
    cells of a large red cube and a small gold sphere. Both are removed, and
    the cyan sphere that the red cube partly occluded is now rendered whole,
    without distortion.
    \item \textbf{Restoring one column (f).} Repeating (e) with one column of
    the red cube unmasked brings back a red object at the cube's position,
    but with a different shape and size.
\end{itemize}

\begin{figure}
    \centering
    \includegraphics[width=1.0\linewidth]{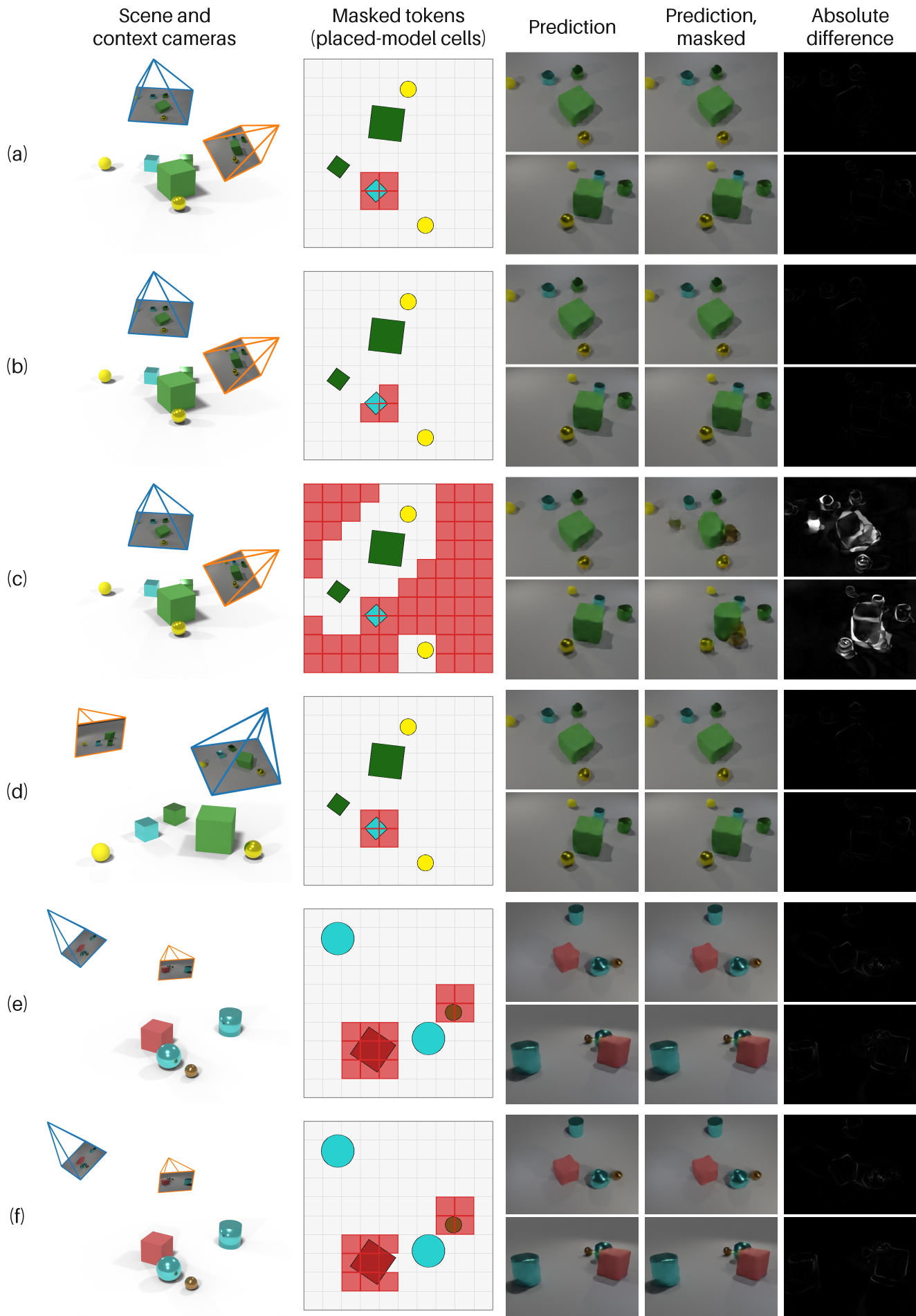}
    \caption{Token masking experiments for "unstructured" version for comparison: see appendix section \ref{sec:locality}.}
    \label{fig:tokens_unstructured}
\end{figure}

\paragraph{Comparison with unstructured memory.}
Figure \ref{fig:tokens_unstructured} apples the procedure to the unstructured model, which has the same architecture, number of tokens and training, but it is missing spatial relations between tokens and the scene. The top-down panel only shows which indices are masked, because tokens do not have any obvious relation to geometry or position. Masking the small number of tokens leaves the content of the scene unchanged, however replacing some of the memory in experiment (c)  damages the whole scene instead of removing one object.

\end{document}